\documentclass[letterpaper]{article}

\usepackage[dblblindworkshop, final]{neurips_2026}

\usepackage{amsmath}
\usepackage{amssymb}
\usepackage{mathtools}
\usepackage{booktabs}
\usepackage{xcolor}
\usepackage{graphicx}
\usepackage{multirow}
\usepackage{enumitem}

\usepackage[utf8]{inputenc}
\usepackage[T1]{fontenc}
\PassOptionsToPackage{hyphens}{url}
\usepackage{hyperref}
\usepackage[capitalize,noabbrev]{cleveref}
\usepackage{microtype}
\usepackage{algorithm}
\usepackage{algorithmic}
\usepackage{pifont}
\usepackage{makecell}

\title{Position: A Blueprint for the Reflect-Abstract-Integrate Architecture for Agent Self-Evolution from Production Failures}

\workshoptitle{Towards Test-Time Continual Learning Agents (TTCL) Workshop}

\author{%
  Rudrendu Kumar Paul \\
  Boston University \\
  Boston, MA, USA \\
  \texttt{rudrendupaul2022@gmail.com} \\
  \And
  Sourav Nandy \\
  University of Texas at Austin \\
  Austin, TX, USA \\
  \texttt{sourav.nandy@gmail.com}
}

\begin{document}

\maketitle

\begin{abstract}
Production AI agents fail regularly on multi-step tasks, yet most agent frameworks discard failure information after logging an error. We propose the Reflect-Abstract-Integrate (RAI) architecture for parameter-free agent self-evolution from production failures. \textit{Reflect} performs causal chain extraction on a failed trajectory, identifying the step at which execution diverged from the goal state instead of only recording that the episode failed. \textit{Abstract} generalizes the resulting causal chain into a transferable conditional avoidance rule by replacing task-specific identifiers with structural type variables, so that a single failure can inform structurally similar tasks in other domains. \textit{Integrate} continually maintains the resulting rule set through importance weighting, accumulating each rule's measured contribution to failure prevention over its application history and pruning low-value rules to guard against both rule bloat and degradation of previously successful strategies. RAI requires no parameter updates: the entire self-evolution loop operationalizes self-improvement from environment feedback entirely in-context, through rule injection at planning time rather than weight updates. We position RAI against reflect-only methods such as Reflexion and Self-Refine, experience-accumulation methods such as ExpeL and EvolveR, and training-based methods such as ETO, and argue from the structure of the architecture and from gaps identified in the failure-analysis literature that step-level causal grounding combined with importance-weighted integration addresses weaknesses that instance-specific reflection and untargeted experience accumulation do not. This paper presents RAI as a proposed architecture and a mechanistic argument for its design. We have not executed a controlled empirical evaluation, and we describe, as a direction for future work, the evaluation methodology that such a test would require.
\end{abstract}

\section{Introduction}

A compliance review agent retrieves a policy document, extracts key clauses, cross-references them against a submitted report, and generates a gap analysis. Steps one through four execute correctly. At step five, the agent formats the gap analysis as bulleted text when the downstream consumer expects structured JSON with severity scores. The task fails, the agent retries with the same error, and the operator escalates to manual processing.

Analysis of 1,600+ multi-agent traces identified 14 failure modes across system design, inter-agent misalignment, and task verification \citep{Cemri_2025}. A study of agent failures across ALFWorld, GAIA, and WebShop showed that step-level debugging feedback yields up to 26\% relative improvement in task success \citep{Zhu_2025}.

Existing self-improvement methods address fragments of this problem. Reflexion \citep{Shinn_2023} stores verbal self-reflections in an episodic buffer, yet these reflections are instance-specific: a formatting error on a compliance report teaches nothing about the same error on an invoice task. ExpeL \citep{Zhao_2024} and EvolveR \citep{Wu_2025} accumulate experience-derived insights without causal analysis of \textit{why} failures occur at the step level, while ETO \citep{Song_2024} learns from failure trajectories through contrastive optimization, an approach that requires parameter updates unavailable to API-only frontier models.

This is a position paper. We argue for a specific architecture, RAI, on the strength of its mechanistic design and its fit against gaps in the cited failure-analysis and self-improvement literature; measured results play no part in that argument. We state this framing here, at the outset, so readers do not have to infer it from a limitations section on a later page. We propose RAI, a parameter-free self-evolution framework that: (1) performs causal failure chain extraction at the step level, (2) generalizes failures into transferable conditional avoidance rules, and (3) applies importance-weighted rule integration designed to guard against catastrophic forgetting. This paper develops the architecture and argues for its design against the gaps identified above; it does not report an empirical evaluation, a limitation we return to directly in Sections~5 and~6.

\section{Related work}

\Cref{tab:comparison} positions RAI against five prior methods on four structural properties drawn from published descriptions of each method. Reflexion \citep{Shinn_2023} and Self-Refine \citep{Madaan_2023} reflect on failures without cross-episode memory or causal analysis; both are reported to plateau after a small number of cycles because reflections bind to specific task instances. ExpeL \citep{Zhao_2024} and EvolveR \citep{Wu_2025} accumulate experience-derived insights but observe \textit{that} a trajectory failed without identifying \textit{which} step caused it. ETO \citep{Song_2024} learns from failure trajectories via contrastive optimization, though this requires parameter updates. LATS \citep{Zhou_2024} uses tree search with in-context reflection and is parameter-free, yet performs no causal failure analysis and generates no transferable rules. Voyager \citep{Wang_2023} prevents forgetting through a skill library, but performs no failure analysis of its own. We designed RAI to combine step-level causal analysis, rule generalization across tasks, and forgetting prevention, all without parameter updates; whether it achieves this in practice is an empirical question we have not yet tested.

\begin{table}[t]
\caption{Structural comparison of agent self-improvement methods, based on published descriptions of each method's design.}
\label{tab:comparison}
\centering
\small
\begin{tabular}{@{}lcccc@{}}
\toprule
Method & \makecell{Causal\\analysis} & \makecell{Rule\\abstract.} & \makecell{Forgetting\\prevent.} & \makecell{Param.\\free} \\
\midrule
Reflexion & \ding{55} & \ding{55} & \ding{55} & \ding{51} \\
Self-Refine & \ding{55} & \ding{55} & \ding{55} & \ding{51} \\
ExpeL & \ding{55} & Partial & \ding{55} & \ding{51} \\
EvolveR & \ding{55} & \ding{51} & \ding{55} & \ding{55} \\
ETO & \ding{55} & \ding{55} & \ding{55} & \ding{55} \\
Voyager & \ding{55} & \ding{55} & \ding{51} & \ding{51} \\
\textbf{RAI (proposed)} & \ding{51} & \ding{51} & \ding{51} & \ding{51} \\
\bottomrule
\end{tabular}
\end{table}

\section{The RAI architecture}

We define RAI as a proposed formalization. An agent executes task $\tau$ as a state-action-observation trajectory $T = (s_1, a_1, o_1, \ldots, s_n, a_n, o_n)$ \citep{Yao_2023} with outcome $y \in \{0, 1\}$, where a continuous trajectory reward $r$ reported by the task environment is binarized to failure ($y = 0$) whenever $r < \theta$ for a task-specific success threshold $\theta$ (for WebShop, $\theta = 1.0$ per the benchmark's own reward definition, so the IL+RL agent's documented $r = 0.2$ trajectory analyzed in Section~4 gives $y = 0$). Given a stream of $(T, y)$ pairs, the agent maintains a rule set $\mathcal{R}$ conditioning its policy $\pi$. The design objective is to maximize cumulative success subject to a strategy preservation constraint:
\begin{equation}
\max_{\mathcal{R}} \sum_{t=1}^{N} y_t \quad \text{s.t.} \quad \frac{|\{y_t = 1 : \tau_t \in \mathcal{S}_{\text{prev}}\}|}{|\mathcal{S}_{\text{prev}}|} \geq \delta
\label{eq:objective}
\end{equation}
where $\mathcal{S}_{\text{prev}}$ is the set of previously successful task types and $\delta$ is a target preservation threshold (we propose $\delta = 0.95$ as a strict default motivated by the goal of near-zero regression on previously working behavior). This objective states the design goal the mechanisms below are built to satisfy; it is not a claim that any deployment has been measured to satisfy it.

\subsection{Reflect: causal chain extraction}

When $y = 0$, the Reflect module identifies the \textit{divergence point}: the earliest step $k$ where execution deviated from the goal state, through three operations.

\textbf{Step alignment} compares each output $o_i$ against the expected intermediate state derived from the task specification. \textbf{Divergence detection} flags the first step where $o_k$ violates an expected property, recording the action $a_k$, state $s_k$, and property violated. \textbf{Causal attribution} traces backward from $k$ to determine whether the root cause is a direct error at step $k$ or a propagated error from an earlier step $j < k$, producing a causal chain $C = (j, \ldots, k)$ with annotated propagation links.

\subsection{Abstract: rule generalization}

The Abstract module converts causal chain $C$ into a conditional avoidance rule $r$ intended to transfer across tasks. It extracts task-independent features (action type at divergence, property category violated, structural pattern of preceding steps), then generalizes by replacing task-specific identifiers with type variables. For example, the failure ``gap analysis formatted as bullets instead of JSON'' from the introduction would generalize to: ``when an analysis step feeds into a structured consumer, verify output schema matches the consumer's expected format.'' Each rule takes the form $r = (\text{condition}, \text{action}, \text{priority})$. This generalization step is the architecture's central bet: whether LLM-driven abstraction reliably produces rules general enough to transfer and specific enough not to misfire is an empirical question we have not tested (see Section~5). The Abstract meta-prompt in Appendix~\ref{app:prompts} relies on a natural-language instruction, ``Return ONLY structured JSON,'' to keep $r$ in the condition-action-priority schema Integrate expects; an instruction alone gives no structural guarantee, since a free-form LLM completion can still emit malformed JSON, drop a required field, or wrap the object in explanatory prose despite the instruction. Constrained decoding, for instance JSON schema-constrained sampling or a grammar-constrained decoder that restricts the model's output distribution to only schema-conforming continuations, would enforce this structure directly at generation time rather than relying on the model to comply with a natural-language request. We view constrained decoding as a natural strengthening of the Abstract module's implementation; it leaves the underlying mechanism unchanged and would guarantee that every emitted $r$ is syntactically well-formed, though it would not by itself guarantee that the rule's content is semantically correct or usefully general, which remains the open empirical question above. A second failure mode concerns the rule's content: the Abstract module could emit a syntactically valid, schema-conforming $r$ whose condition names a structural pattern, for instance a claimed interface affordance or attribute relationship, that never actually appears in the causal chain $C$ it was generalized from. Constrained decoding's schema conformance misses this failure mode entirely, since the resulting JSON stays well-formed while its content misdescribes the failure it purports to explain. Catching it would require validating a candidate rule's condition against the source causal chain $C$ itself, a check the architecture as proposed does not yet specify.

Framed against world models \citep{Ha_2018}, the rule set $\mathcal{R}$ that Abstract produces functions as a lightweight, rule-based mechanism for updating specific facets of the agent's implicit world model, a targeted correction to one predicted state transition rather than a generative or predictive model of environment dynamics in its own right. Formally, injecting a generalized rule into $\pi$ is an in-context constraint on the agent's implicit transition-probability estimate $P(s_{k+1} \mid s_k, a_k)$, pruning branches of the action space that lead to previously observed failure states, without requiring any gradient update to the underlying model. Under this framing, updating the implicit world model by injecting rules is itself a form of test-time in-context learning: the agent's behavior on structurally similar future states changes based on information acquired after deployment, with the context window as the sole substrate for that change since no weight update occurs.

\subsection{Integrate: importance-weighted policy update}

The Integrate module manages $\mathcal{R}$ with two mechanisms.

\textbf{Importance weighting.} Each rule $r_i \in \mathcal{R}$ accumulates statistics over its application history. Let $A_i(t)$ be the number of tasks up to time $t$ where $r_i$ matched the current state, and $P_i(t)$ the subset of those tasks where $r_i$ prevented a failure (the task succeeded, the rule was active, and a counterfactual re-run without $r_i$ failed). The importance weight is:
\begin{equation}
w_i(t) = \frac{P_i(t)}{A_i(t) + \epsilon}
\label{eq:weight}
\end{equation}
where $\epsilon$ is a Laplace smoothing constant (we set $\epsilon = 1$ as a default). By default, we prune rules once $A_i(t) \geq 20$ and $w_i(t) < 0.1$, discarding rules that match frequently but prevent failures less than 10\% of the time; the specific thresholds are design defaults that have not been fit to observed data. The mechanism is that $\epsilon$ enters the denominator alongside $A_i$, so its influence on $w_i$ is largest precisely when $A_i$ is still small relative to $\epsilon$, which is exactly the regime a rule is in immediately after crossing the pruning-eligibility threshold; as $A_i$ grows well past $\epsilon$ with continued use, the smoothing term's effect on the ratio shrinks and $w_i$ converges toward the rule's true long-run prevention rate. A larger $\epsilon$ therefore makes pruning more aggressive toward young, thinly-evidenced rules, demanding a higher demonstrated prevention rate before a rule is judged worth keeping, while a smaller $\epsilon$ lets those same early rules survive on weaker evidence. In particular, the strategy-preservation threshold $\delta$ (Equation~\ref{eq:objective}) and the smoothing constant $\epsilon$ are unvalidated design defaults: no tuning or sensitivity study produced them, and we would expect both to require adjustment to fit a given deployment's failure-rate and risk profile.

To illustrate, purely qualitatively and not from any simulated or observed run, why $\epsilon$ matters most for early, high-variance rules: at the pruning-eligibility boundary $A_i = 20$, a rule survives the $w_i \geq 0.1$ cutoff only if $P_i \geq 0.1 \cdot (20 + \epsilon)$. With $\epsilon = 1$, that requires $P_i \geq 2.1$, so a rule that has prevented failure in 3 of its first 20 matches, a 15\% observed rate, survives. Raising $\epsilon$ to 20 nearly doubles the effective denominator at this same $A_i$, from 21 to 40, and raises the survival requirement to $P_i \geq 4$, so that same rule, at that same 15\% observed rate, would now be pruned.

\textbf{Conflict resolution.} When multiple rules $\{r_{j_1}, \ldots, r_{j_m}\}$ match the current task state simultaneously, the module selects the top-$K$ rules (with $K=5$ as the default) by priority score:
\begin{equation}
\text{priority}(r_i, t) = \alpha \cdot w_i(t) + (1 - \alpha) \cdot \frac{t_i}{t}
\label{eq:priority}
\end{equation}
where $t_i$ is the timestamp of rule $r_i$'s most recent successful application and $\alpha$ weights prevention rate over recency (we propose $\alpha = 0.8$ as a default that favors demonstrated effectiveness while using recency only as a tiebreaker). At planning time, the module injects the selected top-$K$ rules into the agent's context as conditional constraints: ``when [condition], avoid [action].''

\textbf{Open question: direct contradiction.} The priority score in Equation~\ref{eq:priority} ranks rules that all match the current state, but it does not detect the harder case of two matching rules whose prescribed actions directly contradict one another, for instance one rule instructing the agent to always emit JSON output and another instructing it to always emit Markdown for the same class of task. Equation~\ref{eq:priority} would still rank one rule above the other and inject only it, but this outcome is a byproduct of the ranking: the ranking mechanism itself never detects or reasons about logical contradiction between rules. We treat contradiction handling as an open design question the architecture does not yet answer. As a stated default fallback that leaves the underlying belief-revision problem unresolved, we propose that the module simply keep the pipeline executable by breaking the tie in favor of the most recently validated rule, that is, the higher $t_i$ in Equation~\ref{eq:priority}, and withholding the other for that turn until a dedicated resolution mechanism is designed. Two resolution strategies seem plausible at the design level, though neither has been implemented or tested: flag contradictory rules for human review instead of resolving them automatically, since a genuine contradiction likely signals an upstream error in Abstract's generalization, or let the higher-priority rule take precedence by default, logging the conflict for later audit instead of discarding it silently. This tension is not unique to RAI: non-monotonic logic and belief-revision theory formalize the same problem for symbolic knowledge bases, most notably through the AGM postulates for rational belief change \citep{Alchourron_1985}, and in expert-systems terms, adding a new conditional rule can invalidate a previously derived safe action in exactly the way AGM's revision operators formalize for theory change. A recency-based tie-break, as proposed above, is a stated default that keeps the pipeline executable without resolving the underlying problem: from a formal-systems perspective it is brittle, since it can thrash between two contradictory rules across successive tasks as each is most-recently-validated in turn, with no mechanism to notice the oscillation. A more principled alternative direction is a rule-subsumption mechanism: instead of breaking ties by recency alone, the module would attempt to detect when one matching rule is logically more specific than another, for instance when a new rule's condition is a strict refinement of an older rule's condition over the same structural type variables, and let the specific rule subsume the general one for the overlapping case instead of merely outranking it. Formally, if $\text{cond}(r_i) \subseteq \mathcal{X}$ denotes the set of structural type-variable bindings a rule's condition matches, with $\mathcal{X}$ the space of bindings Abstract's generalization step can produce, then $r_i$ subsumes $r_j$ (written $r_i \sqsubset r_j$) exactly when $\text{cond}(r_i) \subsetneq \text{cond}(r_j)$: $r_i$'s matched-state set sits strictly inside $r_j$'s, and conflict resolution would apply the strict-subset rule $r_i$ in place of the strict-superset rule $r_j$ wherever both match. We flag rule subsumption as a stronger candidate mechanism than the recency tie-break for future work; we have not designed its detection procedure or implemented it, and it does not resolve the harder case of genuine contradiction between two rules at the same level of specificity, which remains the open design question stated above. We do not adjudicate between these options here.

Subsumption, as formalized above, resolves only the case where one rule's matched-state set is a strict subset of another's. It says nothing about the more common case of partial overlap, where two rules' conditions intersect without either containing the other: for instance, a rule $r_i$ whose condition matches all JSON-formatted outputs and a rule $r_j$ whose condition matches all financial-domain tasks, with a current state, a financial task that happens to produce JSON output, that satisfies both. Here neither $\text{cond}(r_i) \subsetneq \text{cond}(r_j)$ nor $\text{cond}(r_j) \subsetneq \text{cond}(r_i)$ holds, so subsumption is undefined and gives no guidance on which rule should defer to the other. Two fallback strategies seem plausible for this case, though neither is designed or tested here. When the two rules' prescribed actions do not conflict, as in the JSON/financial example, where verifying output schema and applying financial-domain formatting conventions are compatible, the module could inject both matching rules simultaneously, letting the top-$K$ ranking in Equation~\ref{eq:priority} decide how many additional partially-overlapping rules to admit instead of forcing a single winner. When the two rules' actions do conflict, the module could fall back to the same recency-based tie-break proposed above for direct contradiction, treating conflicting partial overlap as a special case of the contradiction problem instead of building a separate mechanism for it. We leave the choice between these fallbacks, and the design of a general partial-overlap detection procedure, as an open question alongside subsumption and contradiction handling above. Injecting both matching rules verbatim also raises a distinct engineering concern, independent of which fallback above is chosen: two overlapping conditional instructions competing for space in the agent's context window read as redundant, near-duplicate constraint text, and long, instruction-dense prompts are widely reported to dilute a model's attention to the highest-priority instruction as a result. We do not measure this effect here; we flag a deduplication or merging step between rule selection and injection as a plausible mitigation, one that would collapse overlapping conditional rules sharing a common action clause into a single consolidated instruction instead of injecting each rule's text separately. Designing and validating that merging procedure, however, remains future engineering work outside the scope of the architecture proposed here.

Algorithm~\ref{alg:rai} in the appendix gives the pseudo-code for the proposed RAI self-evolution loop.

\section{A worked example on a documented benchmark failure}
\label{sec:example}

To make the abstract description of Reflect, Abstract, and Integrate concrete, we apply RAI's proposed mechanism, as an analytical thought exercise, to a real, published multi-step failure trajectory from the WebShop benchmark \citep{Yao_2022}, one of the three benchmarks in the step-level failure-analysis result cited in Section~1 \citep{Zhu_2025}. We label this explicitly: this is an illustrative application of the architecture to real benchmark input and output data; we did not execute a run. No implementation of RAI exists, and every claim below about what Reflect or Abstract ``would'' produce is our own manual walkthrough, not a measured system output.

WebShop's analysis section documents paired example trajectories comparing a human expert against an IL+RL agent on the same shopping instruction \citep{Yao_2022}. For the instruction ``I want to find white blackout shades that are 66 inches in width and 66 inches in height. They need to be easy to install [...],'' the paper reports the human expert reaching reward $r=1.0$ over eight actions: search, select an item, return to search, search again with a refined query, select a second item, then explicitly choose the two matching options (\texttt{opt: 66"w x 66"h}, \texttt{opt: cordless bottom up-blackout-white}) before buying \citep{Yao_2022}. The IL+RL agent's documented trajectory on the same instruction reaches only $r=0.2$ over three actions: \texttt{search[white blackout shades 65 inches in width and 66 inches in height]}, \texttt{choose[item: Window...]}, \texttt{choose[Buy]} \citep{Yao_2022}. Under the binarization rule defined in Section~3, this reward falls below WebShop's success threshold of $\theta=1.0$, giving $y=0$ and making the trajectory a valid target for Reflect.

RAI's Reflect module, as defined in Section~3.1, operates on this $y=0$ trajectory $T = (s_1, a_1, o_1, \ldots, s_n, a_n, o_n)$ and locates a divergence step within it. Here $n=3$, and WebShop's published record gives the action taken at each step, letting Reflect's three operations apply across more than a single point, unlike a benchmark that reports only a terminal answer. Step alignment compares the agent's first action against the instruction's stated attributes: the instruction specifies a width of 66 inches, but the agent's search query reads ``65 inches in width,'' a one-digit mismatch against a stated attribute. Divergence detection places the divergence point at step~1 rather than at the terminal action, since the query itself, before any item is even retrieved, already diverges from the goal state. Causal attribution traces forward from step~1: the malformed query constrains the item pool from which the agent selects \texttt{item: Window...} at step~2, and step~3 (\texttt{choose[Buy]}) compounds a second, independent violation, since it skips the option-selection actions (\texttt{opt: ...}) the human trajectory performs twice before buying. The resulting causal chain $C$ has two links: a content violation propagated from step~1 into step~2's item pool, and a verification violation introduced directly at step~3, where the agent commits to purchase without selecting or checking any product option against the instruction.

Abstract would generalize this two-link chain into a candidate rule along the lines of: ``when a task instruction specifies more than one attribute value that a query or search action encodes as free text, verify each encoded value against the instruction before issuing the query; and when the interface exposes selectable options for instruction-specified attributes prior to a terminal commit action, select and verify those options before committing, rather than transitioning directly from item selection to commit. Does not apply when the interface exposes no selectable options for the attributes in question.'' Read against Section~3.2's world-model framing, this rule targets one narrow correction to the agent's implicit model of what committing a multi-attribute purchase requires; it does not amount to a general shopping-task capability. Integrate would insert this rule into $\mathcal{R}$ with an initial priority and begin tracking $A_i$ and $P_i$ as the rule is subsequently matched against later tasks specifying multiple attributes over a query-then-commit interface, for example other WebShop instructions that pair a numeric dimension with a categorical option such as color or finish.

This walkthrough shows how the three modules are intended to compose against a real, citable, multi-step failure, tracing a causal chain across more than one step rather than collapsing to a single terminal judgment. It does not demonstrate that the Abstract module reliably produces rules at the right level of generality, that the rule sketched here would in fact transfer to other multi-attribute tasks, that the Integrate module's importance weighting correctly separates useful from spurious rules in practice, or that the architecture as a whole improves task success relative to any baseline. Establishing those claims requires the evaluation described next.

\section{Toward empirical evaluation}
\label{sec:evaluation}

We have not executed a controlled evaluation of RAI. We describe here the evaluation design we consider necessary to test the architecture's central claims, both to make clear what evidence would support or refute the design and to scope the immediate next step for this line of work.

A benchmark suitable for testing RAI needs multi-step tasks spanning several structurally distinct domains, so that cross-domain rule transfer, the specific mechanism the Abstract module is designed to enable, can be measured directly rather than assumed. Success criteria must be machine-checkable, since RAI's Reflect module depends on detecting a divergence from an expected intermediate state; purely subjective tasks would require a different verification mechanism than the one described in Section~3.

Baselines should include, at minimum: no learning (independent execution with no cross-task memory), simple retry (re-attempting with the error appended to context), experience replay (retrieving the most similar prior successful trajectory), and Reflexion \citep{Shinn_2023} (verbal self-reflection without causal analysis or generalization). Comparing against experience replay and Reflexion specifically isolates the marginal contribution of causal chain extraction and rule abstraction, the two mechanisms RAI adds beyond prior parameter-free approaches.

Metrics must capture both directions of the design objective in Equation~\ref{eq:objective}: failure-rate reduction on new and repeated task types, and strategy preservation on task types the agent previously succeeded on. A self-evolving policy that reduces failures while silently degrading previously reliable behavior has not solved the problem RAI is designed to address, so preservation cannot be an afterthought in the evaluation. An ablation removing each of Reflect, Abstract, and importance weighting individually is necessary to attribute any observed effect to a specific mechanism instead of to the architecture as a whole. LLM-driven pipelines are noisy, so a single run is not evidence; the protocol calls for multiple independent runs with variance reporting before any result is treated as more than anecdote. An observed failure-rate reduction could still be run-to-run noise rather than a genuine advantage of RAI over the Reflexion baseline, so we propose a concrete bar for a future study to clear: $p < 0.05$ on a paired t-test over matched task instances, with each pair drawn from the same task run under both methods so that per-task variance is differenced out rather than pooled across the independent runs described above.

Operationally, the primary cost RAI adds is additional LLM calls for the Reflect and Abstract modules, triggered only on failed tasks rather than on every task processed; this overhead scales with the failure rate of the underlying agent rather than with total task volume, which is a qualitative property of the design worth noting even without a measured cost figure attached to it.

\section{Limitations and future work}

The central limitation of this paper is that it presents RAI as an architecture and a mechanistic argument grounded in the failure-analysis and self-improvement literature, without a controlled empirical evaluation. The numeric defaults given in Section~3 ($\delta$, $\epsilon$, the pruning threshold, $K$, $\alpha$) are proposed defaults motivated by the design goals of strategy preservation and low-quality rule filtering; they are not values fit to observed data, and we would expect them to require tuning in any real deployment.

Beyond the absence of empirical validation, we anticipate several failure modes on mechanistic grounds. Causal attribution would plausibly degrade on trajectories exceeding roughly eight steps, where chain-of-thought analysis is likely to struggle to trace long error propagation chains, though this is a hypothesis rather than a measured finding. The Abstract module may over-generalize, producing rules that match tasks they should not; importance weighting is designed to compensate through pruning, but any warm-up period before a rule accumulates enough application history would introduce noise in the interim. The architecture as described is scoped to tasks with checkable, relatively deterministic success criteria; extending it to subjective tasks or embodied agents would require domain-specific adaptation of the feature-extraction and generalization prompts sketched in Appendix~\ref{app:prompts}, and its behavior in those settings is untested.

\section{Conclusion}

RAI proposes a way to convert production agent failures into durable, transferable improvement through causal chain extraction, conditional rule generalization, and importance-weighted policy integration. Where reflect-only methods tie improvement to a whole-trajectory verbal reflection and experience-accumulation methods store raw or lightly abstracted trajectories, RAI grounds rule generation in a step-level causal chain and generalizes failures into structural rules; where training-based methods require parameter updates, RAI requires none, operating entirely through in-context rule injection. We have argued for this design from the structure of the architecture and from gaps in the cited literature rather than from executed experiments. The empirical validation sketched in Section~\ref{sec:evaluation}, including cross-domain transfer measurement and a preservation-aware evaluation protocol, remains the step that would establish RAI's practical value.

\bibliographystyle{plainnat}
\bibliography{references}

\appendix
\section{RAI Self-Evolution Algorithm}
\label{app:algorithm}

\begin{algorithm}[t]
\caption{RAI Self-Evolution Loop (proposed)}
\label{alg:rai}
\begin{algorithmic}[1]
\REQUIRE Agent $\mathcal{A}$, task stream $\{\tau_1, \tau_2, \ldots\}$, rule set $\mathcal{R} = \emptyset$
\FOR{each task $\tau_t$}
    \STATE Retrieve top-$K$ rules from $\mathcal{R}$ matching $\tau_t$
    \STATE Execute $\tau_t$ with augmented policy $\pi(\cdot | \mathcal{R}_K)$
    \STATE Observe trajectory $T_t$ and outcome $y_t$
    \IF{$y_t = 0$ (failure)}
        \STATE $C_t \leftarrow \text{Reflect}(T_t)$ \COMMENT{Causal chain}
        \STATE $r_t \leftarrow \text{Abstract}(C_t)$ \COMMENT{Generalized rule}
        \STATE $\mathcal{R} \leftarrow \text{Integrate}(r_t, \mathcal{R})$
    \ENDIF
    \IF{$t \bmod 10 = 0$}
        \STATE Update $w_i$ for all $r_i \in \mathcal{R}$; prune if $w_i < 0.1$
    \ENDIF
\ENDFOR
\end{algorithmic}
\end{algorithm}

\section{Illustrative meta-prompts for the Reflect and Abstract modules}
\label{app:prompts}

The Reflect and Abstract operations described in Section~3 could be implemented as prompted LLM calls over the execution trace. Below we give illustrative meta-prompt templates showing one way to structure these calls; they make the architecture's operations concrete, but they have not been tuned, tested, or validated against any held-out tasks. Both templates would receive the full execution trace $T = (s_1, a_1, o_1, \ldots, s_n, a_n, o_n)$ as input.

\subsection{Reflect meta-prompt}

\begin{small}
\begin{verbatim}
You are a root cause analyst for AI agent failures.

Given the following failed execution trace, identify the DIVERGENCE POINT:
the earliest step where execution deviated from achieving the goal.

TASK SPECIFICATION:
{task_specification}

EXECUTION TRACE (steps, actions, and observations):
{execution_trace}

FINAL OUTCOME: FAILURE
FAILURE DESCRIPTION: {failure_description}

Your analysis:
1. DIVERGENCE POINT: Identify step k where execution first went wrong.
   Format: "Step k: [action taken] produced [output] but should have
   produced [expected property]"

2. ROOT CAUSE: Is the error at step k a direct mistake, or did it
   propagate from an earlier step j < k?
   If propagated: trace the causal chain from j to k.

3. CAUSAL CHAIN: List the sequence [step j -> ... -> step k] with
   the property violated at each link.

Return ONLY structured JSON:
{
  "divergence_step": <int>,
  "root_cause_step": <int>,
  "error_type": "<direct|propagated>",
  "causal_chain": [{"step": <int>, "violation": "<description>"}],
  "violated_property": "<category: format|content|ordering|verification>"
}
\end{verbatim}
\end{small}

\subsection{Abstract meta-prompt}

\begin{small}
\begin{verbatim}
You are a rule generalization engine for AI agent improvement.

Given a causal chain from a specific agent failure, generate a
TRANSFERABLE CONDITIONAL AVOIDANCE RULE that prevents this class
of failure across structurally similar tasks.

CAUSAL CHAIN:
{causal_chain_json}

ORIGINAL TASK CONTEXT:
{task_context}

Instructions for generalization:
1. Replace all task-specific entities (document names, URLs, field
   names, format specs) with TYPE VARIABLES (e.g., <document>,
   <structured_consumer>, <data_field>).
2. The condition should match at the structural level (e.g.,
   "analysis step feeds into structured consumer") not the instance
   level (e.g., "gap_analysis.md feeds into report_generator.py").
3. The rule should be falsifiable: state conditions under which it
   does NOT apply.

Return ONLY structured JSON:
{
  "rule_id": "<uuid>",
  "condition": "<when X structural pattern is present>",
  "avoidance_action": "<avoid Y action type>",
  "violated_property": "<format|content|ordering|verification>",
  "not_applicable_when": "<conditions that exclude this rule>",
  "priority": 0.5,
  "source_step": <divergence_step>,
  "generalization_confidence": <0.0-1.0>
}
\end{verbatim}
\end{small}

\end{document}